\documentclass[twocolumn,10pt]{asme2e}
\usepackage{amsmath}
\usepackage{graphicx} 
\usepackage{amssymb}
\usepackage{capt-of}
\usepackage{stfloats}
\usepackage{xcolor}
\usepackage{url}

\confshortname{DMD2027\\[3pt]}
\conffullname{the 2027 Design of Medical Devices Conference\\[3pt]}

\confdate{March 29-31}
\confyear{2027}
\confcity{Minneapolis, MN}
\confcountry{USA}

\papernum{DMD2027-10XX}

\title{Enhancing Shower Independence Through Pseudo-Static Balancing and Accessible Tactile Controls}

\author{%
    Zhiyu Ren$^{1}$,\hspace{1em}
    Jianyu Zhang$^{2}$,\hspace{1em}
    Girish Krishnan$^{1,2}$%
    \thanks{Address all correspondence to this author.
    Email: gkrishna@illinois.edu.}
    \affiliation{%
        $^{1}$Department of Industrial and Systems Engineering,
        University of Illinois Urbana-Champaign,
        Urbana, Illinois, 61801\\[6pt]
        $^{2}$Department of Mechanical Sciences and Engineering,
        University of Illinois Urbana-Champaign,
        Urbana, Illinois, 61801\\[6pt]
    }
}

\begin{document}

\maketitle    

\begin{abstract}
{\it Showering is often one of the first Activities of Daily Living (ADLs) to become difficult following age-related decline, injury, or mobility impairment. This paper presents a showerhead and hose system designed to support seated showering for older adults and mobility impaired individuals. The proposed showerhead is statically stable at all locations within the bath area, can be manually repositioned with minimal effort, and provide direct access to flow and temperature controls. The shower hose system uses a Loc-Line modular hose and a spring-loaded gravity-compensating cable mechanism to manually reposition and hold it in place through cable tension and joint friction. In one embodiment, a spring-loaded button mechanism releases the cable for repositioning, and automatically locks it. A tactile interface near the showerhead enables servomotor-driven adjustment of the faucet-lever, allowing users to regulate flow/temperature without reaching for distant controls. Recursive forward kinematics and quasi-static equilibrium analysis evaluate spatial constraints and common cable-tension feasibility. Workspace analysis found 81.81\% of configurations within the representative bath volume to be statically feasible for an anchor height of 2.250~m, with feasibility increasing with the anchor height.  Prototype demonstrations validated stable positioning toward four representative body regions and successful operation of the tactile faucet operation.}
\end{abstract}


\section{INTRODUCTION}
\label{sec:introduction}

Population aging is increasing the need for assistive technologies that support independence in everyday life. The World Health Organization projects that the global population aged 60 years and older will reach 2.1 billion by 2050 \cite{who2025ageing}. Maintaining independence in activities of daily living(ADLs) is therefore an important objective for assistive device design. Bathing deserves particular attention: longitudinal research has identified bathing disability as a potential gateway to disability in other essential daily activities \cite{gill2006bathing}. Bathroom safety is also a concern. A United States surveillance study found that bathroom injury rates increased with age and that falls accounted for most injuries \cite{cdc2011bathroom}. These findings motivate accessible showering technologies that accommodate users' physical abilities and support independent personal care.

For older adults with mobility limitations, showering involves challenges beyond entering and leaving the bathing area. Interviews with older adults using wheeled mobility devices identified difficulties with lifting arms, reaching different body regions, handling showerheads, and maintaining balance \cite{bhowmick2026showering}. For individuals who shower while seated, directing the water stream and accessing the faucet controls present related design challenges. A handheld showerhead allows direct aiming but requires continued support during use. A holder frees the hand, but repositioning depends on its accessibility and adjustment range. Water-temperature adjustment presents a separate reaching requirement when the faucet is distant from the seated user. These tasks motivate a design that combines repositionable showerhead support with accessible flow and temperature controls.

This paper employs a pseudo-static balancing approach that combines friction-based locking with spring-assisted gravity compensation controlled by a button. The hose is constructed from a chain of friction-locked ball-and-socket joints (commercially known as Loc-Line), which provide distributed resistance to motion. A spring-loaded retractable cable attached near the showerhead offsets the majority of the gravitational load associated with the showerhead and hose. The cable compensation mechanism reduces gravitational moments, while the distributed friction within the continuum structure provides residual stability and position holding. Holding the button releases the cable lock for manual movement, while releasing it locks the cable length to assist position holding. Tactile inputs near the showerhead command an actuator that rotates the bathing lever, allowing the user to adjust the water temperature without reaching directly for the faucet. This arrangement addresses both showerhead positioning and access to controls while retaining direct user operation.

This paper presents the integrated device design, computational analysis, and physical prototype demonstrations. A quasi-static model accounts for angle-dependent joint friction, gravity, and cable tension to determine whether a common admissible tension satisfies the holding constraints of all joints. Monte Carlo sampling estimates the statically feasible workspace subject to all-node spatial constraints, while a sensitivity analysis evaluates the influence of cable anchor height. Prototype demonstrations illustrate showerhead positioning for representative seated showering postures, button-controlled repositioning and holding, and tactile operation of the faucet lever from the proximal of showerhead.

\section{RELATED WORK}
\label{sec:related_work}

Static balancing provides a mechanical approach to reducing the effort required to reposition a supported load. Herder developed a theoretical framework for statically balanced spring mechanisms, in which elastic forces compensate gravitational loading across the operating range \cite{herder2001energy}. For an articulated support with many joints, achieving exact gravity compensation throughout its configuration space presents a more demanding design problem. An alternative is to combine spring assistance with frictional holding: the spring-supported cable contributes a compensating moment, while joint friction resists the remaining unbalanced moment. This principle underlies the pseudo-static balancing approach investigated in our previous ShowerFlex mechanism \cite{ren2026showerflex}.

Friction-based supports offer a practical means of manually positioning and holding a device. Loc-Line modular hoses use interconnected ball-and-socket segments whose interface friction allows the assembly to retain an adjusted shape. Related structures have also been developed specifically for showerhead support. Luettgen and Cammack described a flexible shower arm assembled from interconnecting segments, with frictional interfaces providing both spatial adjustability and load support \cite{luettgen2003flexible}. Such structures must accommodate competing requirements: sufficient friction to resist the moment generated by the showerhead, and sufficiently low resistance for convenient manual adjustment. Commercial slide-bar systems provide another positioning approach through an adjustable showerhead mount, although adjustment is guided by the installed bar rather than by reshaping an articulated support.

Our previous ShowerFlex design combined a friction-held modular support with a spring-loaded retractable reel to assist showerhead positioning \cite{ren2026showerflex}. The present work builds on this architecture by introducing a button-controlled cable lock, allowing users to explicitly switch between repositioning and holding. It also incorporates tactile inputs near the showerhead for remote operation of the faucet lever. This integration responds to reported difficulties with handling showerheads and the expressed interest in accessible, integrated controls \cite{bhowmick2026showering}. The accompanying analysis evaluates whether a common cable tension can satisfy all joint holding constraints and examines how installation height influences the statically feasible workspace.

\section{DESIGN AND METHODOLOGY}
\label{sec:design_methodology}

\begin{figure}[t]
    \centering
    \includegraphics[width=0.65\linewidth]{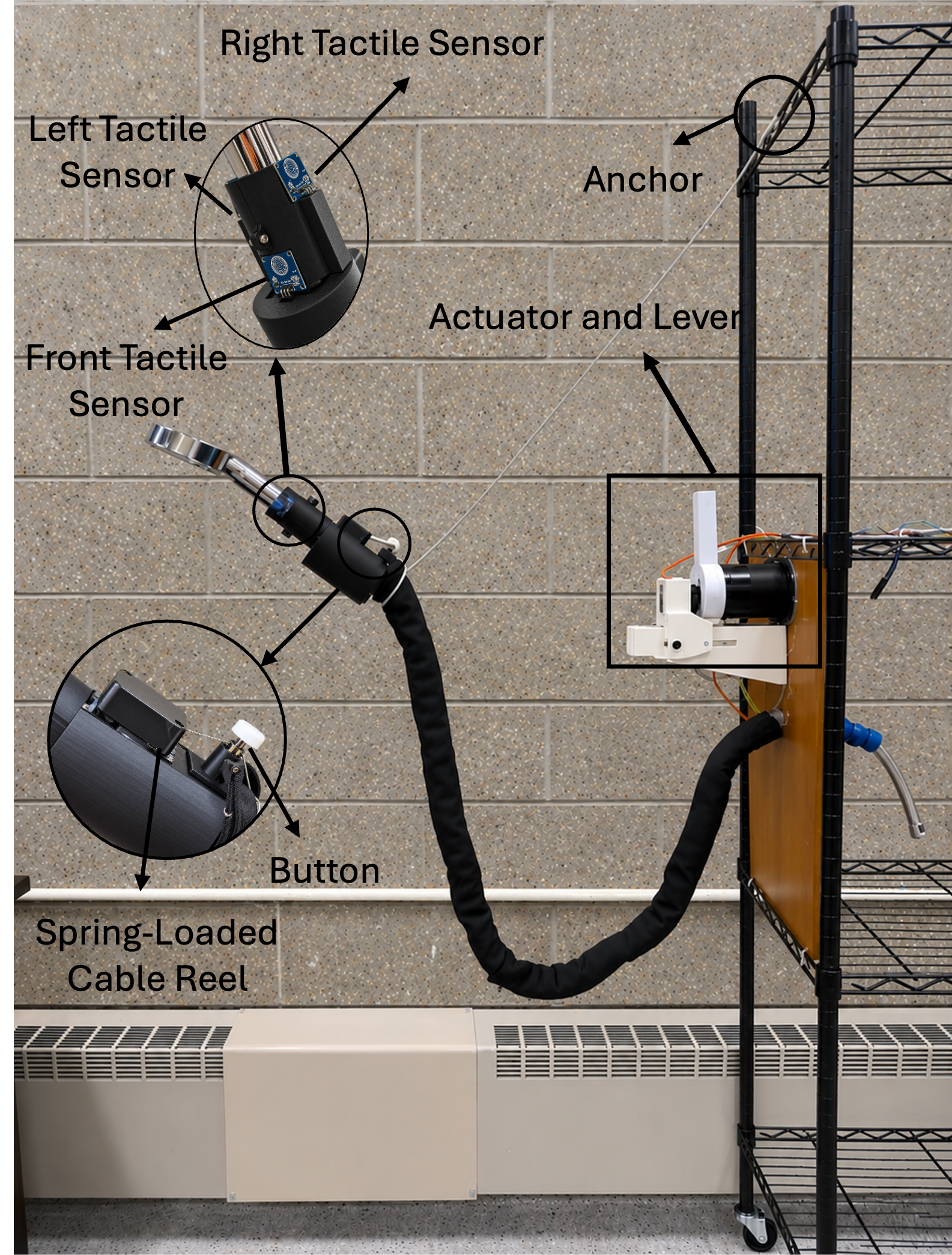}
    \caption{Overview of the assistive showering prototype, showing the continuum mechanism, tactile sensor interface, retractable reel, button, and actuator-driven faucet lever. The reel is mounted near the showerhead and connected by a cable to a fixed overhead anchor.}
    \label{fig:system_overview}
\end{figure}

The proposed system combines manually adjustable showerhead support with tactile faucet control to address positioning and control-access challenges during seated showering. This section describes the integrated mechanism and interface, followed by a recursive forward kinematic model for calculating the support geometry and a static equilibrium analysis for evaluating configuration holding. Together, these models provide the basis for the workspace and auxiliary anchor height analyses.

\subsection{Mechanism Design and Tactile Interface}
The device integrates a Loc-Line modular support, a cable-based gravity-compensation and locking mechanism, and a tactile interface near the showerhead. The support consists of interconnected hollow ball-and-socket segments through which the water hose is routed. Relative rotation between adjacent segments permits adjustment of the showerhead position and orientation, while friction at the joint interfaces provides resistance to unintended motion. Fig.~\ref{fig:system_overview} shows the physical prototype and the principal components of the positioning and tactile-control mechanisms.

A spring-loaded cable reel mounted near the showerhead connects to a fixed overhead anchor through a supporting cable. Pressing and holding the release button unlocks the cable, allowing it to extend or retract as the user manually repositions the showerhead. The reel moves with the showerhead assembly, while the overhead anchor remains fixed. Releasing the button locks the cable at its current extension. The resulting cable-length constraint and friction at the ball-and-socket joints jointly support the selected configuration. This arrangement provides pseudo-static balancing, in which cable support and joint friction resist gravitational loading without requiring exact gravity compensation.


This device integrates three TTP223B capacitive touch sensors near the showerhead so that a seated user can operate the faucet without reaching for its lever. As shown in Fig.~\ref{fig:system_overview}, one sensor is placed on the front of the interface for water on/off control, and two sensors are placed on the left and right for temperature and flow adjustment. An Arduino reads the digital output of each sensor and sends a position command through a PCA9685 PWM driver to an actuator mechanically coupled to the faucet lever. The controller issues one command when contact begins, so the user lifts their finger and taps again to make another adjustment. Each tap on the front sensor switches the faucet between its open and closed presets, corresponding to servo commands of \(90^\circ\) and \(180^\circ\), respectively. Each tap on the left sensor moves the lever one step toward a warmer setting, while each tap on the right sensor moves it one step toward a cooler setting. A step changes the current servo command by \(9^\circ\) in the corresponding direction, subject to the programmed angle limits.

\subsection{Recursive Forward Kinematic Modeling}
\label{subsec:kinematics}

The support is modeled as a serial chain containing $N$ ball-and-socket joints and $N$ rigid links of length $L$. Nodes are numbered from the fixed base $\mathbf{p}_1$ to the distal end $\mathbf{p}_{N+1}$. Joint $i$ is located at $\mathbf{p}_i$ and rotates link $i$. Its configuration is described by the bending direction $\phi_i$ and bending magnitude $\theta_i$, without an independent axial-spin coordinate. All analytical angles are expressed in radians.

The local bending axis is the unit vector
\begin{equation}
\mathbf{k}_i =
\begin{bmatrix}
0\\
-\sin\phi_i\\
\cos\phi_i
\end{bmatrix}.
\label{eq:bending_axis}
\end{equation}
Writing its components as $k_{x,i}$, $k_{y,i}$, and $k_{z,i}$, the associated skew-symmetric matrix is
\begin{equation}
[\mathbf{k}_i]_{\times} =
\begin{bmatrix}
0 & -k_{z,i} & k_{y,i}\\
k_{z,i} & 0 & -k_{x,i}\\
-k_{y,i} & k_{x,i} & 0
\end{bmatrix},
\label{eq:skew_matrix}
\end{equation}
such that $[\mathbf{k}_i]_{\times}\mathbf{v}=\mathbf{k}_i\times\mathbf{v}$. Using Rodrigues' rotation formula \cite{rodrigues1840,lynch2017modern}, the local rotation matrix is
\begin{equation}
\mathbf{R}_i =
\mathbf{I}
+\sin\theta_i[\mathbf{k}_i]_{\times}
+(1-\cos\theta_i)[\mathbf{k}_i]_{\times}^{2}.
\label{eq:rodrigues}
\end{equation}

The accumulated orientation of link $i$ in the global frame is
\begin{equation}
\mathbf{R}_i^{\mathrm{acc}}
=
\mathbf{R}_0\prod_{j=1}^{i}\mathbf{R}_j,
\label{eq:accumulated_rotation}
\end{equation}
where the ordered product is $\mathbf{R}_1\mathbf{R}_2\cdots\mathbf{R}_i$, and $\mathbf{R}_0$ specifies the fixed base orientation. Here, $\mathbf{R}_0=\mathbf{I}$. Node positions follow from
\begin{equation}
\mathbf{p}_{i+1}
=
\mathbf{p}_i
+
L\mathbf{R}_i^{\mathrm{acc}}\mathbf{e}_x,
\qquad
\mathbf{e}_x =
\begin{bmatrix}
1&&0&&0
\end{bmatrix}^{T}.
\label{eq:node_positions}
\end{equation}
The showerhead position is approximated by $\mathbf{p}_{\mathrm{end}}=\mathbf{p}_{N+1}$. The cable attaches at node $n$, with position $\mathbf{p}_n$.

\subsection{Static Equilibrium Analysis}

This paper applies the joint moment balance established in the previous ShowerFlex study \cite{ren2026showerflex} to the configurations generated by the kinematic model above. As shown in Fig.~\ref{fig:system_overview}, the support cable pulls from its attachment point near the showerhead toward the fixed overhead anchor, while the showerhead weight acts vertically downward. At each joint, static friction must resist the residual bending moment due to these loads. For a given configuration, let \(\mathcal{T}_i\) denote the interval of cable tensions for which the residual bending moment at joint \(i\) does not exceed its static friction limit. A configuration is statically feasible if a single nonnegative cable tension satisfies all \(N\) joint constraints:
\begin{equation}
\begin{gathered}
\exists\,T \geq 0 \quad \text{such that} \quad T \in \mathcal{T}_{\mathrm{global}},\\
\mathcal{T}_{\mathrm{global}} = \bigcap_{i=1}^{N}\mathcal{T}_i.
\end{gathered}
\label{eq:common_tension}
\end{equation}

The angle-dependent static friction limit \(\tau_{f,\max}(\theta_i)\) was measured in the previous ShowerFlex study \cite{ren2026showerflex} using a four-node assembly with only the distal joint free to rotate. At each preset bending angle, the mass suspended from the end of the assembly was varied to identify the threshold of joint motion. The gravitational moment at this threshold was used to estimate the maximum static friction torque. A polynomial fit to the measurements provides the friction torque limit used in this analysis.

\section{RESULTS}

\begin{figure}[b]
    \centering
    \begin{minipage}[t]{0.49\linewidth}
        \centering
        \includegraphics[width=\linewidth]{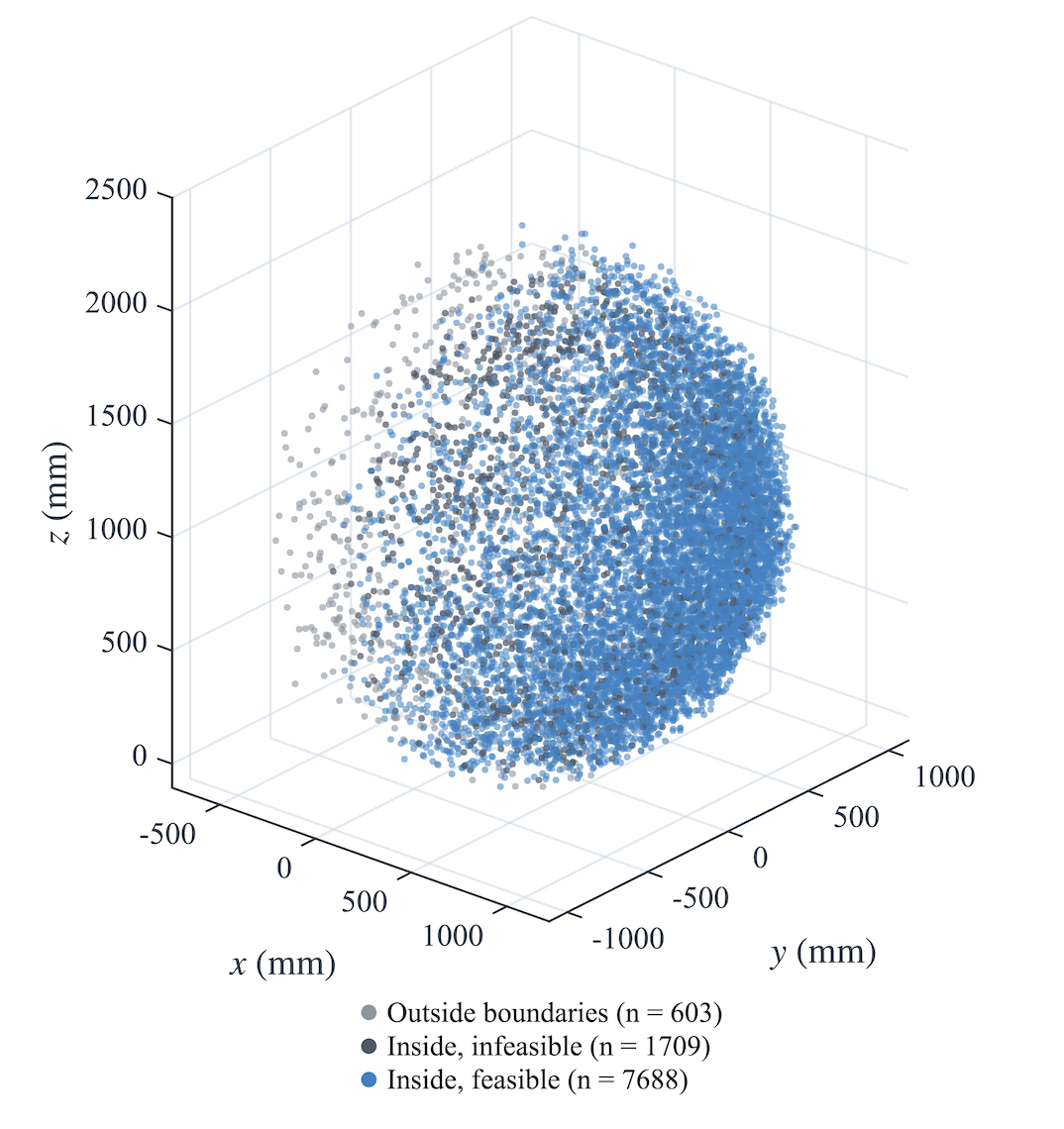}
        \par\smallskip
        \small (a) Sample classification
    \end{minipage}
    \hfill
    \begin{minipage}[t]{0.49\linewidth}
        \centering
        \includegraphics[width=\linewidth]{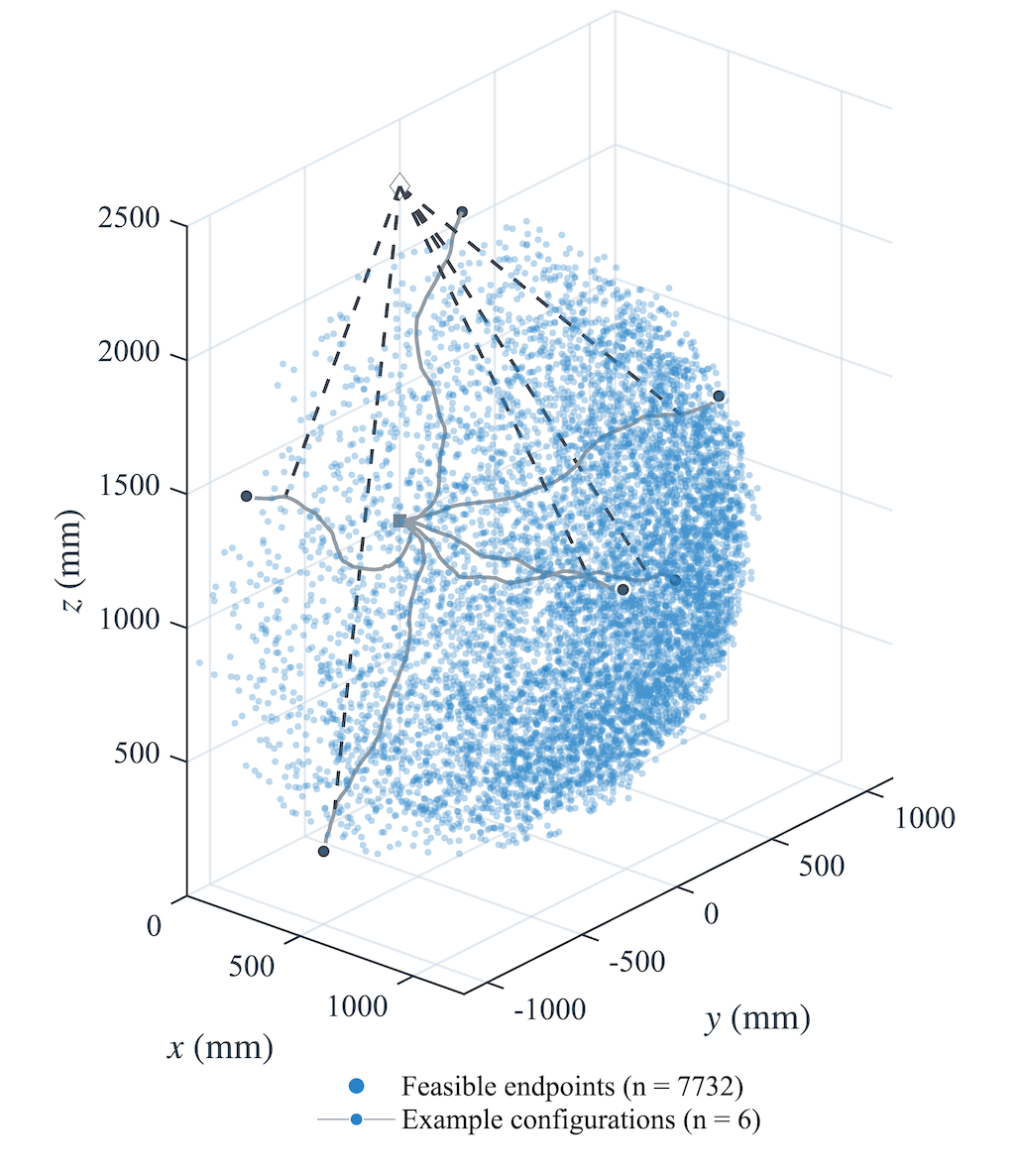}
        \par\smallskip
        \small (b) Feasible workspace
    \end{minipage}
    \caption{Workspace analysis at an auxiliary anchor height of 2250~mm: (a) Endpoint positions of all 10,000 sampled configurations, classified by all-node spatial constraints and static feasibility. (b) The 7,688 feasible endpoints and six representative complete configurations. Black solid curves indicate the support shapes, and dashed lines connect their cable attachment nodes to the auxiliary anchor.}
    \label{fig:workspace}

    \par\medskip

    \begin{minipage}{\linewidth}
        \centering
        \captionof{table}{Classification of the Monte Carlo samples.}
        \label{tab:workspace_results}
        \begin{tabular}{lrr}
            \hline
            Classification & Count & Percentage \\
            \hline
            Outside boundaries & 603 & 6.03\% \\
            Inside, statically infeasible & 1,709 & 17.09\% \\
            Inside, statically feasible & 7,688 & 76.88\% \\
            \hline
            Total & 10,000 & 100.00\% \\
            \hline
        \end{tabular}
    \end{minipage}
\end{figure}

\begin{figure}[b]
    \centering
    \includegraphics[width=\linewidth]{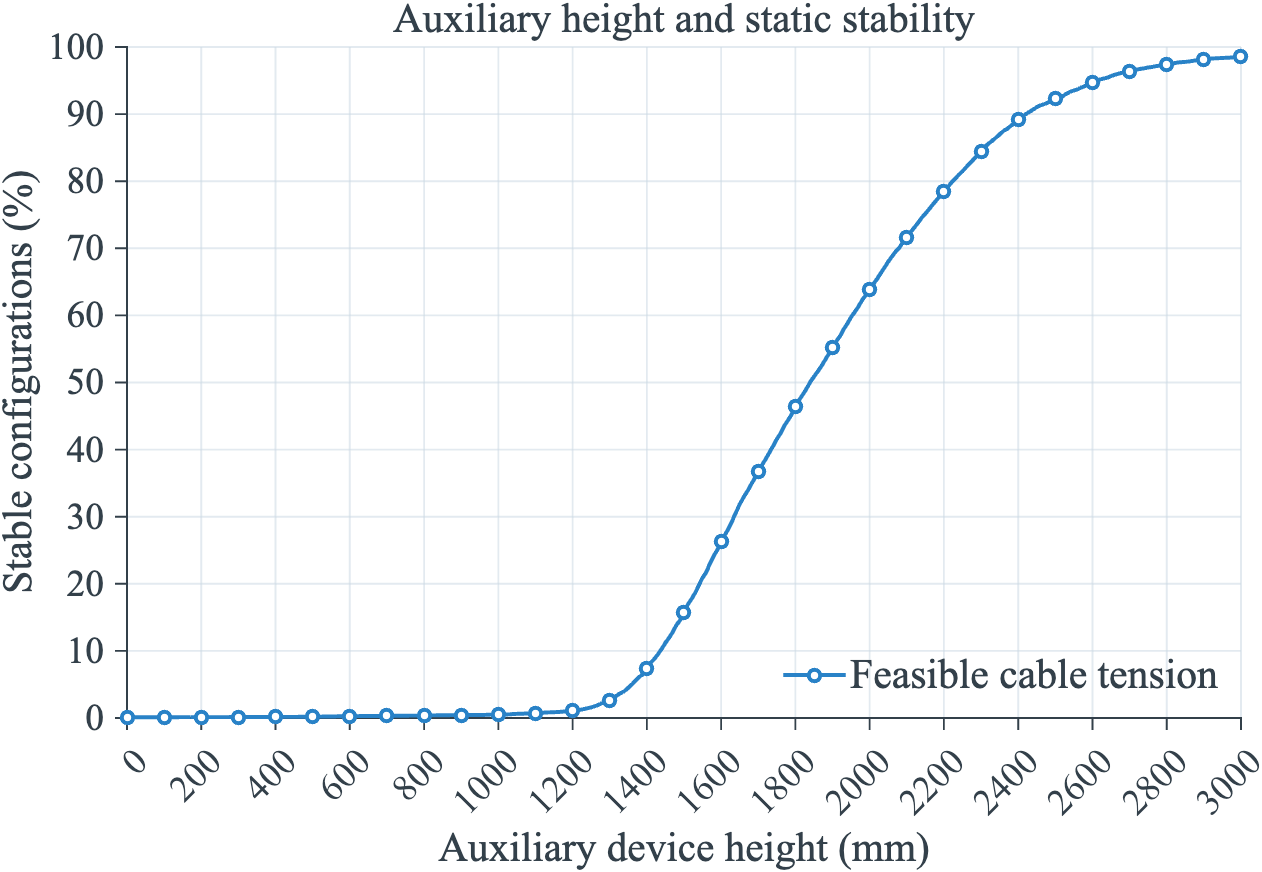}
    \caption{Effect of auxiliary anchor height on the statically feasible fraction of 9,385 configurations satisfying the spatial boundary constraints. The same configurations were evaluated at every height.}
    \label{fig:height_sensitivity}
\end{figure}

\begin{figure*}[t]
    \centering
    \begin{minipage}[t]{0.24\textwidth}
        \centering
        \includegraphics[width=\linewidth]{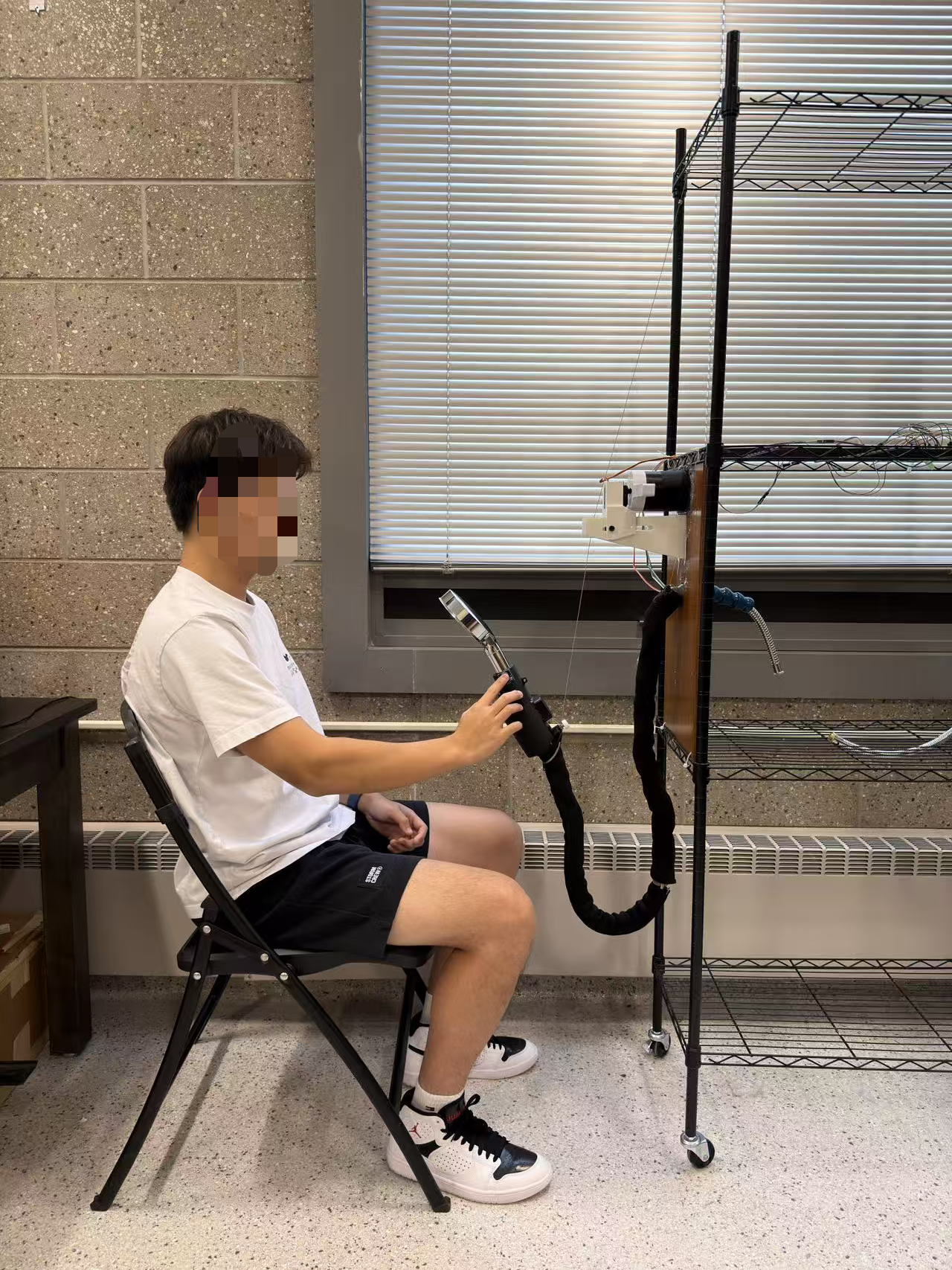}
        \par\smallskip
        \small (a) Front Bathing
    \end{minipage}
    \hfill
    \begin{minipage}[t]{0.24\textwidth}
        \centering
        \includegraphics[width=\linewidth]{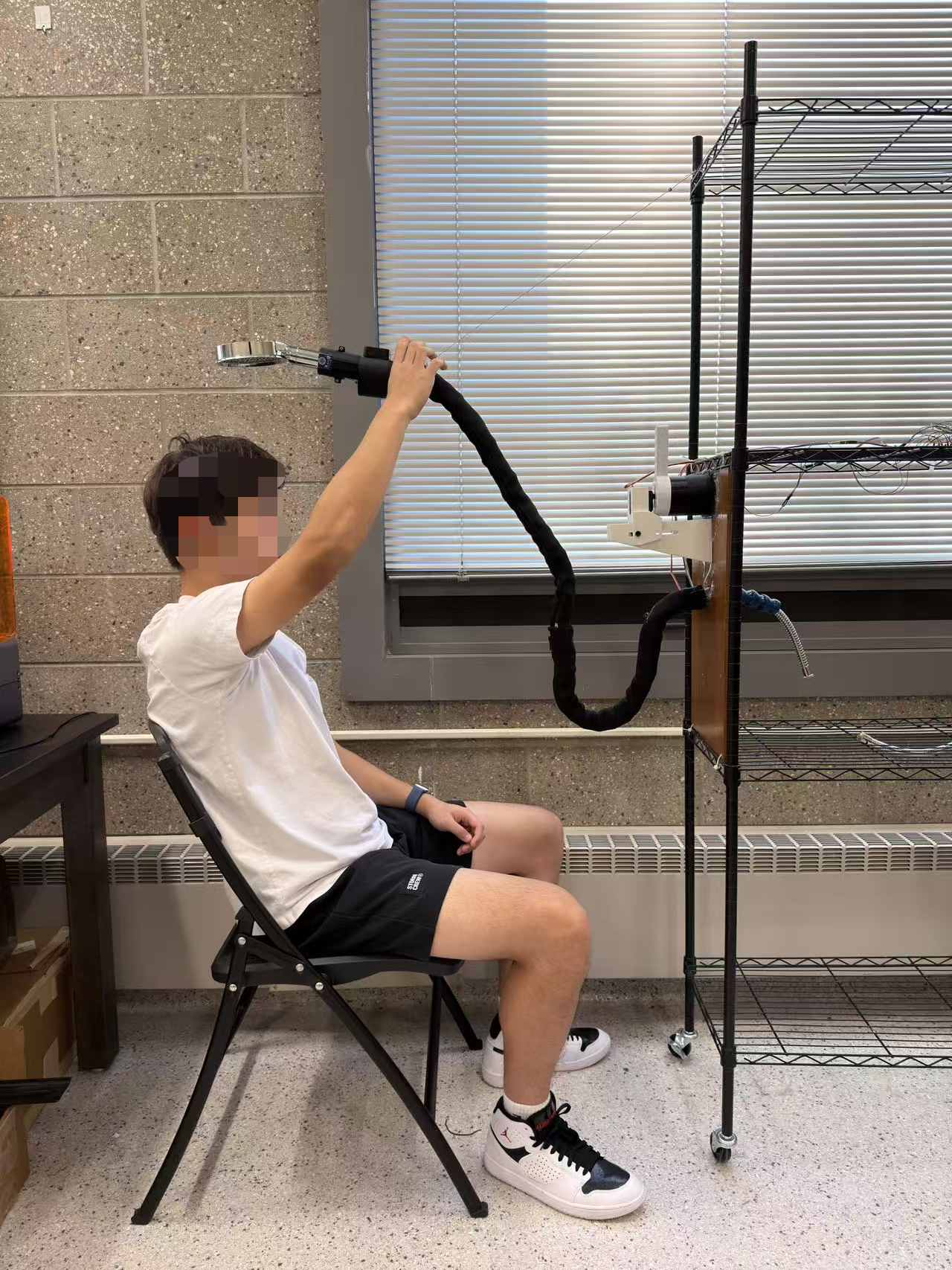}
        \par\smallskip
        \small (b) Head Bathing
    \end{minipage}
    \hfill
    \begin{minipage}[t]{0.24\textwidth}
        \centering
        \includegraphics[width=\linewidth]{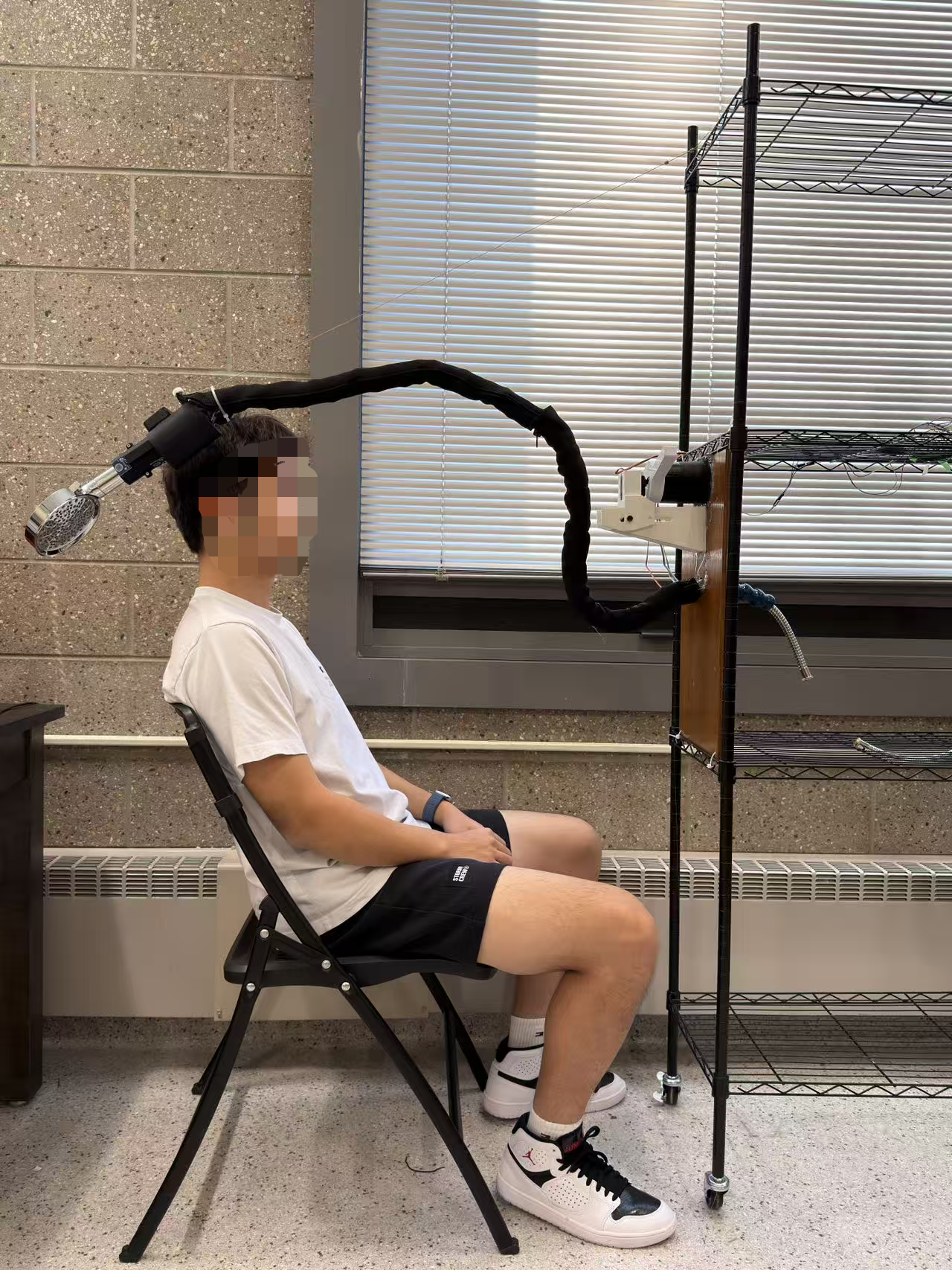}
        \par\smallskip
        \small (c) Back Bathing
    \end{minipage}
    \hfill
    \begin{minipage}[t]{0.24\textwidth}
        \centering
        \includegraphics[width=\linewidth]{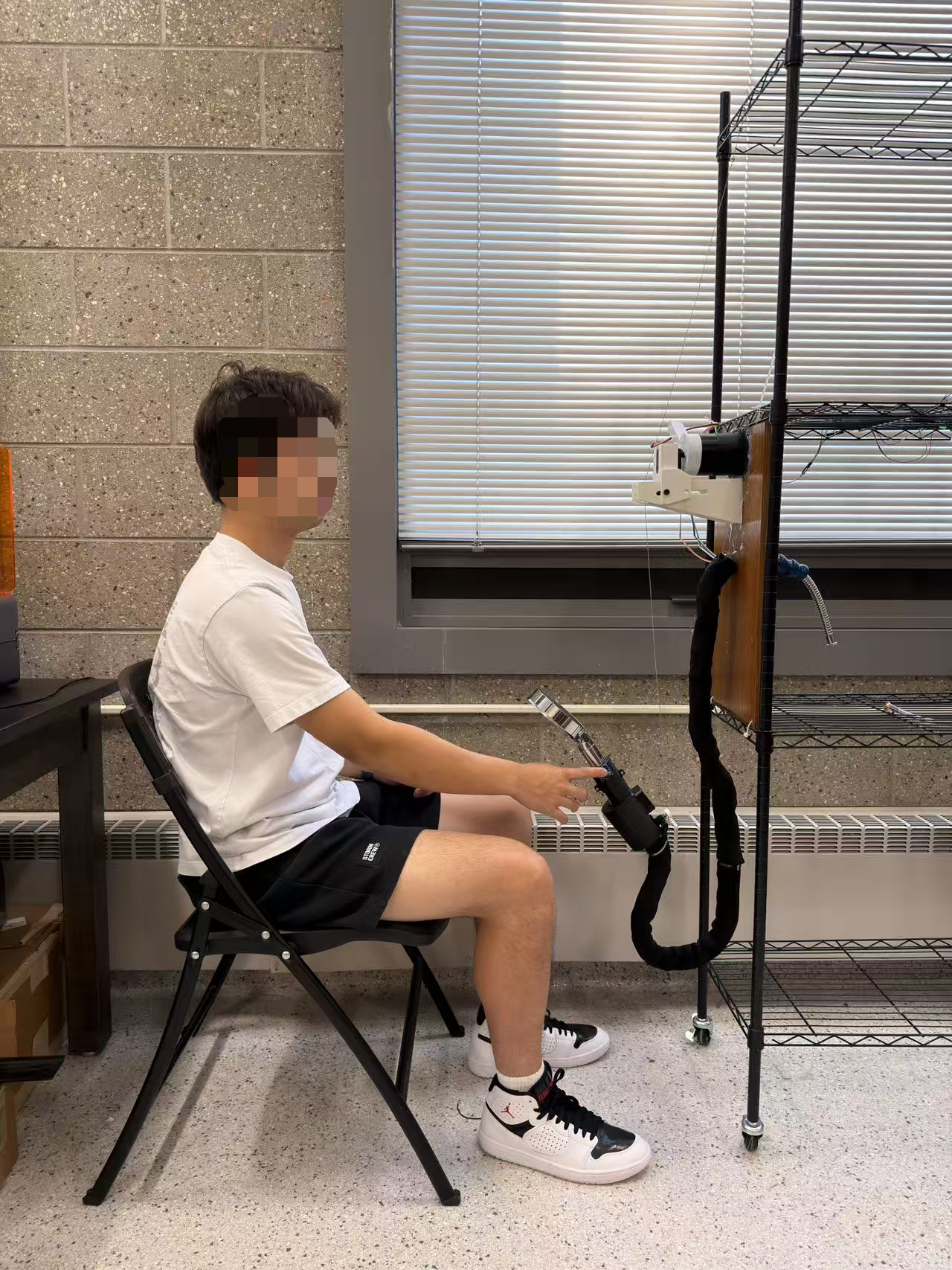}
        \par\smallskip
        \small (d) Legs Bathing
    \end{minipage}
    \caption{Prototype demonstrations of showerhead positioning toward four body regions, with tactile faucet operation and button-controlled repositioning and locking. The photographs show different support configurations and faucet-lever positions during operation.}
    \label{fig:postures}
\end{figure*}

The proposed system was evaluated through workspace analysis, auxiliary anchor height sensitivity analysis, and prototype demonstrations. The recursive forward kinematic model and static equilibrium criterion were used to identify configurations satisfying both all-node spatial constraints and joint holding conditions. The height analysis examined how auxiliary anchor placement affects the fraction of statically feasible configurations. Prototype demonstrations complemented these computational analyses by illustrating showerhead positioning toward four representative body regions and tactile operation of the faucet lever. These evaluations examine the system's positioning capability, installation requirements, and user-operated control functions for seated showering.

\subsection{Statically Feasible Workspace Analysis}

A Monte Carlo method was used to evaluate the sampled statically feasible workspace of the proposed support. The model comprised 51 links, each 25~mm long, with a base position of $(0,0,1000)$~mm and a showerhead mass of 0.7~kg. The auxiliary cable anchor was located at $(0,0,2250)$~mm, and the cable was attached to node 46, with the base numbered as node 1. The ball-and-socket radius was 13~mm.

A total of 10,000 configurations were generated by independently sampling the bending direction of each joint uniformly over $[0,360^\circ)$ and its bending magnitude uniformly over $[0,23.2^\circ]$, where 23.2 is the experimental test limit of joint angle. Each configuration was first checked against the spatial constraints, requiring all nodes to satisfy $x \geq 0$ and $z \geq 0$, with no restriction on $y$. Configurations satisfying these constraints were then evaluated using the common-tension criterion, with an allowable cable tension of $0 \leq T \leq T_{max}$~N.

Of the 10,000 sampled configurations, 603 (6.03\%) violated the spatial constraints (\(x \ge 0\) and \(z \ge 0\) at every node). Among the remaining 9,397 configurations, 7,688 were statically feasible and 1,709 were infeasible. Thus, feasible configurations accounted for 76.88\% of all samples and 81.81\% of the configurations within the spatial boundaries.

Fig.~\ref{fig:workspace}(a) shows the classification of all sampled configurations, while Fig.~\ref{fig:workspace}(b) presents the feasible endpoint distribution and six representative complete configurations with their supporting cables.

These results characterize the sampled statically feasible workspace under the specified geometry, loading, and friction model. The feasibility percentages represent fractions of sampled configurations rather than fractions of workspace volume. The endpoint extrema indicate sampled coordinate ranges and do not establish complete coverage of the enclosed region.

\subsection{Sensitivity Analysis of Auxiliary Anchor Height}

A Monte Carlo parameter sweep was performed to evaluate the influence of auxiliary anchor height on static feasibility. The mechanical parameters and joint-angle sampling distributions were retained from the workspace analysis. Of 10,000 randomly sampled configurations, 9,385 satisfied the spatial boundary constraints. This fixed set of configurations was evaluated at each anchor position $\mathbf{p}_r = [0,0,z_r]^{\mathrm{T}}$, with $z_r$ varied from 0 to 3000~mm in increments of 10~mm. Reusing the same configurations isolated the effect of anchor height from variations in random sampling.

At each height, the statically feasible fraction was calculated as
\begin{equation}
    \eta(z_r) =
    \frac{N_{\mathrm{feasible}}(z_r)}
         {N_{\mathrm{valid}}}
    \times 100\%,
    \label{eq:height_feasibility}
\end{equation}
where $N_{\mathrm{valid}} = 9385$ is the number of configurations satisfying the spatial constraints, and $N_{\mathrm{feasible}}(z_r)$ is the number of configurations satisfying the static stability criteria at anchor height $z_r$.

Fig.~\ref{fig:height_sensitivity} shows that the feasible fraction increased monotonically over the evaluated height range. It remained below 2\% at heights up to 1250~mm, increased to 16.51\% at 1500~mm, and reached 64.38\% at 2000~mm. Increasing the height to 2500 and 3000~mm further increased the fraction to 92.65\% and 98.56\%, respectively.

The improvement became less pronounced at higher anchor positions. Increasing the height from 2000 to 2500~mm raised the feasible fraction by 28.27 percentage points, whereas the increase from 2500 to 3000~mm yielded an additional 5.91 percentage points. Since the sampled configurations and mechanical properties were unchanged, this trend reflects the influence of cable direction on the joint-level moment constraints. The results indicate that anchor height is an important installation parameter for the proposed mechanism, although the sweep does not establish an optimal height beyond the evaluated range.

\subsection{Prototype Demonstration of Positioning and Tactile Control}



The prototype was demonstrated with the showerhead directed toward the front, head, back, and legs, as shown in Fig.~\ref{fig:postures}. With the showerhead directed toward the front, the seated user tapped the interface near the showerhead to operate the faucet without reaching for its lever, as shown in Fig.~\ref{fig:postures}(a). The faucet lever is shown at a different position in Fig.~\ref{fig:postures}(b), illustrating its response to tactile control. The front sensor toggles the faucet between its open and closed presets. For incremental adjustment, a single tap on the left or right sensor commands a \(9^\circ\) servo step toward a warmer or cooler setting, respectively.

To reposition the showerhead from the head to the back, the user held the release button, allowing the support cable to extend or retract as the showerhead moved. Releasing the button locked the cable length. The locked cable and joint friction held the showerhead in the back-directed position, as shown in Fig.~\ref{fig:postures}(c). The user also repositioned the showerhead toward the legs, as shown in Fig.~\ref{fig:postures}(d).

\section{CONCLUSIONS AND FUTURE WORK}

This work addressed two practical challenges in independent showering: supporting a showerhead, and accessing distant faucet controls. The proposed system integrates a pseudo-statically balanced modular support, button-controlled release and locking, and tactile faucet operation near the showerhead. This arrangement allows users to adjust the showerhead position and operate the faucet without continuously supporting the showerhead or directly reaching the faucet lever.


A recursive forward kinematic model was developed to calculate the support geometry and evaluate spatial constraints throughout the articulated chain. A static equilibrium model incorporating gravity, cable tension, and angle-dependent joint friction was used to determine whether a common admissible cable tension could satisfy the holding constraints of all joints. Workspace analysis showed that 81.81\% of configurations within the spatial boundaries were statically feasible at an auxiliary anchor height of 2.250m. A height sensitivity analysis further demonstrated the influence of anchor placement on static feasibility. Prototype demonstrations illustrated showerhead positioning toward four representative body regions and tactile commands for faucet opening and movement toward hot- and cold-water settings.

The current system requires the user to manually reposition the support. Future work will investigate active control that allows users to specify a desired showering region or motion through an accessible interface like voice or gesture. The extension work will target older adults with more severe motor impairments, including those with paralysis who cannot manually reposition the showerhead, with the goal of enabling greater independence in personal care.

\bibliographystyle{asmems4}

\begin{acknowledgment}
This project was developed under a grant from the National Institute on Disability, Independent Living, and Rehabilitation Research (NIDILRR; 90REGE0021) under the auspices of the Rehabilitation and Engineering Research Center on Technologies to Support Aging Among People with Long-Term Disabilities (TechSAge; www.TechSAgeRERC.org). NIDILRR is a Center within the Administration for Community Living (ACL), Department of Health and Human Services (HHS). The authors would like to acknowledge the design suggestions from Prof.Ian M Rice and Prof.Wendy A Rogers from the College of Applied Health at the University of Illinois.
\end{acknowledgment}

\bibliography{Reference}

\end{document}